\documentclass[conference]{IEEEtran}
\IEEEoverridecommandlockouts
\usepackage{cite}
\usepackage{amsmath,amssymb,amsfonts}
\usepackage{algorithmic}
\usepackage{array}
\usepackage{graphicx}
\usepackage{textcomp}
\usepackage{multirow}
\usepackage{xcolor}
\usepackage{blindtext}
\usepackage{fancyhdr}
\usepackage{url}
\usepackage{booktabs}
\usepackage{flushend}
\usepackage{tikz}
\usetikzlibrary{arrows.meta,positioning}
\definecolor{ZSblue}{HTML}{1F77B4}
\definecolor{FTorange}{HTML}{FF7F0E}
\graphicspath{{./}}

\def\BibTeX{{\rm B\kern-.05em{\sc i\kern-.025em b}\kern-.08em
    T\kern-.1667em\lower.7ex\hbox{E}\kern-.125emX}}
\begin{document}

\title{Cross-Activity Transfer Learning for Wearable Heart Rate Forecasting During Loaded Marching \\
}

\author{\IEEEauthorblockN{Muntaqim Ahmed Raju\IEEEauthorrefmark{1}, Ruizhe Ma\IEEEauthorrefmark{1}, John W. Ramsay\IEEEauthorrefmark{2}, and 
David J. Cornell\IEEEauthorrefmark{3}}
\IEEEauthorblockA{\IEEEauthorrefmark{1}Miner School of Computer \& Information Sciences, University of Massachusetts Lowell, Lowell, MA 01854, USA}
\IEEEauthorblockA{\IEEEauthorrefmark{2} U.S. Army Combat Capabilities Development Command Soldier Center, Natick, MA 01760, USA}
\IEEEauthorblockA{\IEEEauthorrefmark{3} Department of Physical Therapy and Kinesiology, University of Massachusetts Lowell, Lowell, MA 01854, USA}
\IEEEauthorblockA{Email: \{MuntaqimAhmed\_Raju, Ruizhe\_Ma, David\_Cornell\}@uml.edu, John.W.Ramsay4.CIV@army.mil}
}

\maketitle

\begin{abstract}
Heart rate (HR) forecasting during loaded ruck marching can support
anticipatory physiological monitoring. However, large-scale ruck march
data collection is logistically challenging, limiting robust model development.
This study investigates whether physical exercise data can serve as a
transferable source domain for ruck march HR forecasting. We formulate
wearable-based HR forecasting as a multivariate, multi-horizon time-series
prediction problem and evaluate in-domain training, zero-shot transfer, and
transfer with ruck march fine-tuning across 10-, 30-, and 60-second horizons.
To distinguish cross-condition transfer from unseen-subject
generalization, we also evaluate a strict subject-independent setting in which
each held-out ruck-march medic is excluded from source-domain pretraining, with
an additional 90-second analysis to characterize longer-horizon transfer.
Under this protocol, fine-tuning reduced mean absolute error (MAE) for the
long short-term memory (LSTM) model from 3.234 to 2.970 bpm at 30 seconds and
from 5.700 to 5.060 bpm at 60 seconds. Extending the analysis to 90 seconds,
MAE decreased from 7.736 to 6.522 bpm. Exact endpoint analysis showed the same
longer-horizon pattern, with fine-tuning improving seven of eight held-out
medics at 30, 60, and 90 seconds. These findings indicate that physical-exercise pretraining provides transferable information for ruck-march HR forecasting, while target-domain adaptation becomes increasingly valuable as prediction lead time increases.
\end{abstract}


\section{Introduction}

Forecasting physiological responses such as heart rate (HR) from internal and external load
during ruck marching can
support anticipatory monitoring of physiological strain and inform
performance and load management
~\cite{yaldiz2023early,lin2023predicting,looney2022predicting,lokare2017activity}.
Such forecasting could support more proactive monitoring of individual
physiological responses during demanding field activities.
As a continuous, non-invasive indicator of internal load, HR captures
inter-individual differences in physiological response across environmental
and operational conditions, enabling timely identification of excessive
strain~\cite{stephenson2021applying}. Recent advances in wearable sensing have
further improved continuous monitoring of workload and physiological response,
supporting data-driven load management
~\cite{zaluska2026wearable,vanbibber2026optimizing,kutilek2017wearable}.

Prior studies have used wearable and multimodal sensor systems to model
performance and physiological strain during military load-carriage tasks.
Multimodal systems incorporating HR, skin temperature, estimated core
temperature, and accelerometry have predicted key outcomes such as
time-to-completion, with gait-related and cardiovascular features
emerging as major contributors~\cite{lin2023predicting}. Individualized
cardiovascular models have also predicted steady-state HR responses from
walking speed and carried load, supporting more precise training intensity
prescription~\cite{looney2022predicting}. Across these studies, HR consistently
appears as a robust marker of physiological strain, metabolic demand, and task
failure under increasing load~\cite{arcidiacono2023peak,looney2020cardiovascular}.
Machine learning models integrating physiological and biomechanical signals
have further enabled fatigue detection and early prediction of adverse events
such as exertional heat stroke~\cite{yaldiz2023early,bustos2021fatigue}. In
particular, HR-driven models for core body temperature estimation and
hyperthermia risk prediction have achieved clinically meaningful accuracy
($\pm$0.5$^\circ$C) with actionable 15--20 minute prediction horizons,
representing a mature application of HR-based modeling in military settings
~\cite{buller2013estimation,laxminarayan2014human,buller2015real}.

However, prior work has primarily used HR to predict downstream outcomes such
as fatigue, heat strain, and performance, rather than forecasting HR itself
~\cite{buller2013estimation,schermann2018probability,buller2022gait,bustos2021fatigue}.
HR forecasting provides a temporally resolved estimate of near-future
internal load and may support earlier identification of emerging physiological
changes.
Despite this potential, tactical strength and conditioning communities still
lack robust resources for forecasting HR under realistic operational
conditions, highlighting the need for adaptable and
generalizable models~\cite{looney2022predicting}. A central barrier is the
scarcity of large-scale, high-quality ruck march data, since field
load-carriage studies are logistically demanding, time-intensive, and
constrained by operational schedules. Our previous work~\cite{raju2026generalize} investigated wearable-based HR forecasting with limited participant-specific ruck-march data, demonstrating that population pretraining provides a stronger initialization for participant-specific adaptation than personalized training from scratch. However, this approach still relies on population-level ruck-march data, which are logistically challenging to collect at scale. The present study addresses a complementary dimension of data scarcity by investigating whether more readily available physical-exercise data can serve as a source domain for HR forecasting during loaded marching, including generalization to previously unseen participants.

Motivated by this gap, we formulate HR forecasting during ruck marching as a
multivariate, multi-horizon time-series prediction problem. HR is predicted
using an autoregressive multivariate framework that combines recent HR history
with wearable-derived workload signals, including velocity, acceleration,
and Player Load. Predictive performance is evaluated at 10-, 30-, and 60-second horizons
to capture immediate and near-term physiological response dynamics relevant to
monitoring and intervention.
The long short-term memory (LSTM) is also evaluated at a 90-second horizon to characterize
longer-range forecasting behavior.
To assess whether physical exercise data provide transferable information
for ruck-march HR forecasting, we compare in-domain training, zero-shot
transfer, and transfer with ruck-march fine-tuning.
Transfer is evaluated under both cross-condition and strict
subject-independent settings, with trajectory- and endpoint-level analyses
across multiple forecasting horizons.

\noindent\textbf{The main contributions of this work are as follows:}
\begin{itemize}

\item We formulate ruck march HR forecasting as a multivariate, multi-horizon
time-series prediction problem using wearable-derived physiological and
workload signals, including HR, velocity, acceleration, and Player Load.

\item We evaluate a transfer-learning framework under both
cross-condition and strict subject-independent settings, including zero-shot
transfer from physical exercise and adaptation using target-domain ruck-march
data.

\item We evaluate trajectory-level and exact endpoint forecasting across
multiple horizons and quantify participant-level uncertainty in transfer performance.

\item We examine whether transfer extends beyond HR persistence through
feature robustness analysis and quantify the amount of target-domain data
required for effective fine-tuning.

\end{itemize}

\section{Problem Formulation}

We formulate heart rate forecasting during ruck march activities as a multi-horizon multivariate time-series problem. Let $\{ \mathbf{x}_t \}_{t=1}^{T}$ denote a multivariate time series sampled at discrete time steps, where each observation is defined as
\begin{equation}
\mathbf{x}_t = \left[ \text{HR}_t, v_t, a_t, p_t \right],
\end{equation}
with $\text{HR}_t$ representing heart rate, $v_t$ velocity, $a_t$ acceleration, and $p_t$ Player Load at time $t$.

At each prediction time $t$, the model receives a fixed-length input window $W$ of past observations:
\begin{equation}
\mathbf{X}_{t-W+1:t} =
\left[
\mathbf{x}_{t-W+1},
\mathbf{x}_{t-W+2},
\ldots,
\mathbf{x}_{t}
\right],
\end{equation}
and predicts a future HR trajectory over a
forecasting horizon of length $H$:
\begin{equation}
\mathbf{y}_{t+1:t+H} =
\left[
\text{HR}_{t+1},
\text{HR}_{t+2},
\ldots,
\text{HR}_{t+H}
\right].
\end{equation}

The forecasting objective is to learn a parameterized mapping
$f_{\theta}(\cdot)$ such that
\begin{equation}
\hat{\mathbf{y}}_{t+1:t+H}
=
f_{\theta}
\left(
\mathbf{X}_{t-W+1:t}
\right),
\end{equation}
where $\hat{\mathbf{y}}_{t+1:t+H}$ denotes the predicted future heart rate sequence.
This mapping is implemented as direct multi-output forecasting, in which all
$H$ future HR values are predicted simultaneously from the input window.


\section{Methodology}

\subsection{Data Description}

The dataset includes wearable sensor measurements collected during physical
exercise sessions and ruck march activities using Catapult Vector S7 devices
(Catapult Sports, Melbourne, Australia) and Polar H9 heart rate monitors
(Polar Electro, Kempele, Finland)~\cite{merrigan2023validation}.
Each record contains time-synchronized HR (bpm), velocity (m/s),
acceleration (g), and Player Load. Player Load is a cumulative
wearable-derived measure of physical work, reported in manufacturer-defined
arbitrary units (AU), and is distinct from the fixed 35-lb pack load.
Physical-exercise data served as the source domain, comprising 34 sessions
from 21 active-duty U.S. Army medics (19 males, 2 females; age:
21.5 $\pm$ 3.4 years; height: 177.1 $\pm$ 7.0 cm; body mass:
82.3 $\pm$ 12.8 kg). Ruck-march data served as the target domain, comprising
13 sessions from 8 medics (8 males; age: 20.3 $\pm$ 2.0 years; height:
176.5 $\pm$ 6.0 cm; body mass: 78.9 $\pm$ 11.7 kg).
The ruck march protocol consisted of a 4-mile march at approximately 4.0 mph
while carrying a 35-lb pack. Seven of the eight target-domain medics also
contributed physical-exercise sessions to the source domain; this overlap is
addressed through the strict subject-independent protocol described in
Section~III-F.

\subsection{Preprocessing and Sequence Construction}
Raw features were recorded at 10 Hz and resampled to 1 Hz to reduce
high-frequency noise, align all channels, and match the slower dynamics of HR.
Within each second, velocity, acceleration, and HR were averaged, while the last
value was retained for Player Load because it is cumulative.
Missing values, representing less than 2\% of the data, were handled using
linear interpolation, and each session was chronologically sorted before window
generation. Supervised samples were constructed using a sliding window with a stride of
1 second. Each sample used an input history of $W = 120$ seconds and paired
targets at $H = 10$, $30$, and $60$ seconds, following the formulation in
Section II.
The LSTM was also evaluated at $H=90$ seconds for longer-horizon
analysis.
Features were standardized using a scaler fit only on the training split within
each experiment and then applied unchanged to the corresponding validation and
test splits to prevent data leakage.

\subsection{Exploratory Autocorrelation Analysis}
\begin{figure*}[!htbp]
\centering
\includegraphics[width=0.48\textwidth]{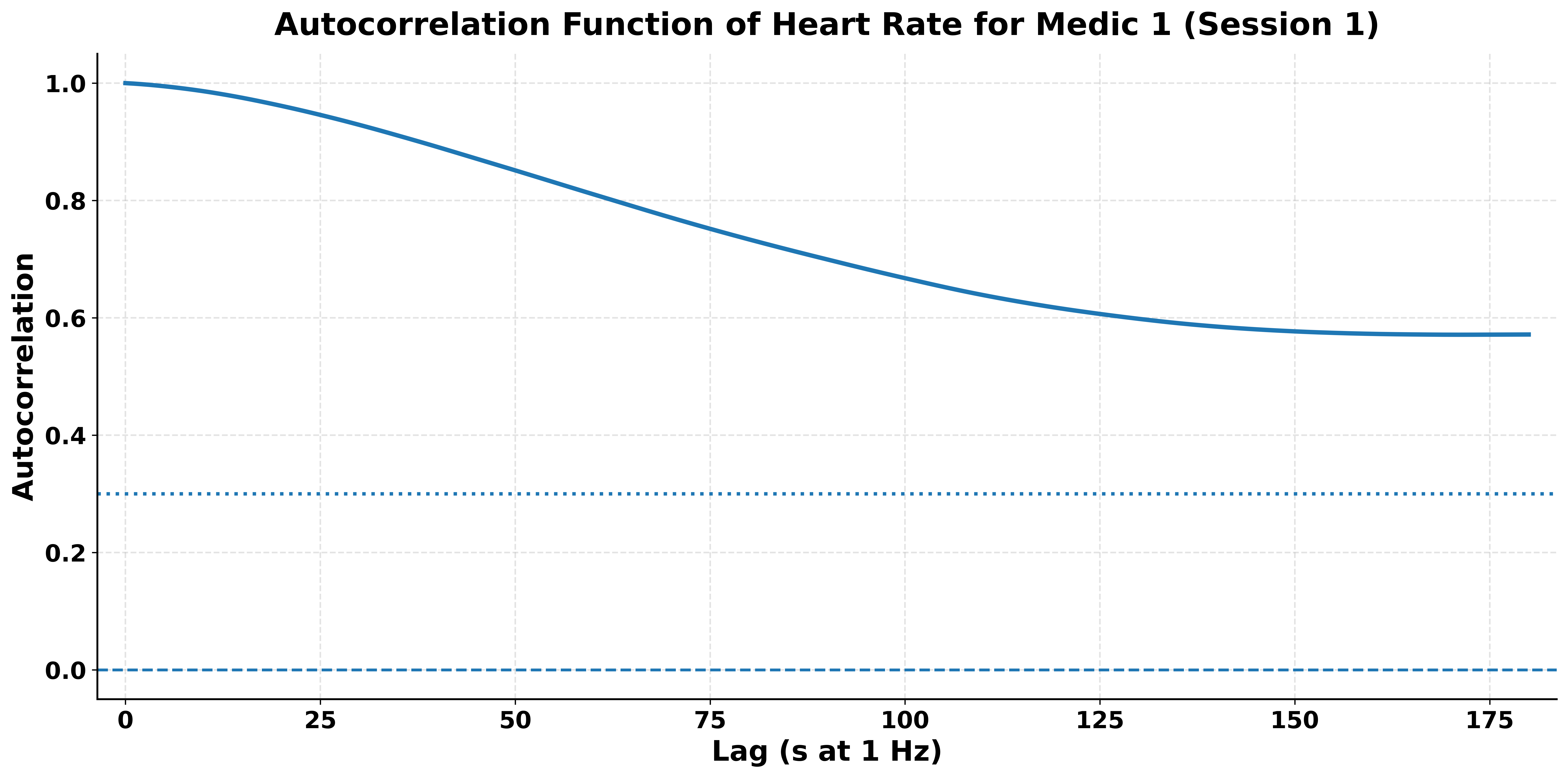}
\hfill
\includegraphics[width=0.48\textwidth]{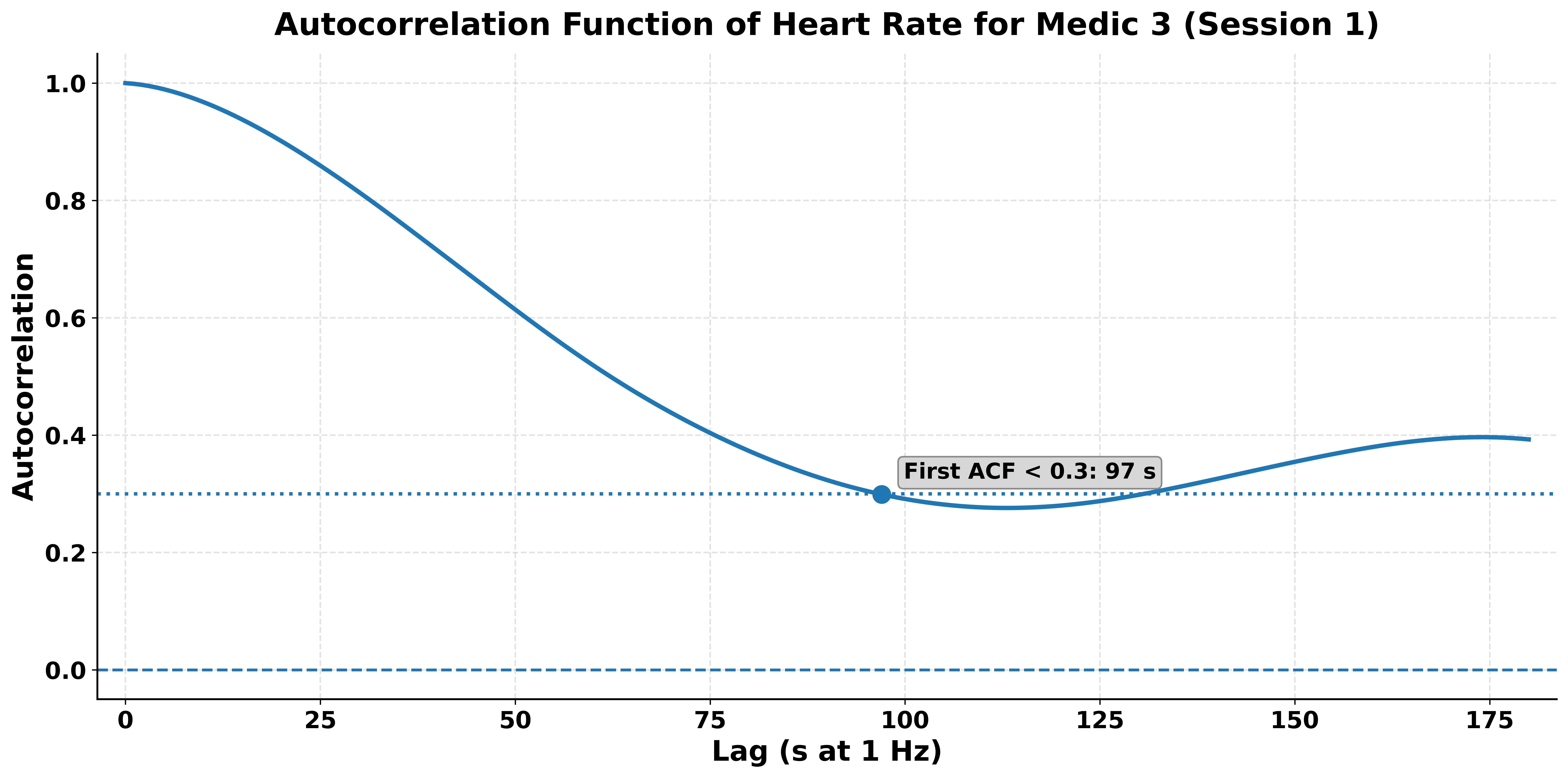}
\caption{Autocorrelation function (ACF) of heart rate for representative sessions. medic 1 (left) exhibits slow decay and long temporal memory, while medic 3 (right) shows faster decay.}
\label{fig:acf}
\end{figure*}

We performed exploratory analysis using only the training data to
characterize HR temporal structure, focusing on autocorrelation to assess
temporal dependence. As shown in Fig.~\ref{fig:acf}, HR exhibits strong temporal
persistence across the training medics, with autocorrelation decaying gradually and
remaining appreciable beyond approximately 90--170 seconds depending on
the individual. This indicates that HR is a slow-changing physiological signal
with pronounced autoregressive behavior. Although the overall pattern is
consistent, decay rates vary across medics, reflecting inter-individual
differences in physiological dynamics. These findings are consistent with the strong autoregressive behavior observed in the forecasting task and provide temporal context for the 120-second input history.

\subsection{Model Architectures}
We evaluated multiple architectures and baselines for wearable-based HR forecasting. The LSTM, Attention-LSTM, and CNN-LSTM used the full multivariate input features: HR, velocity, acceleration, and Player Load. The autoregressive neural baseline and persistence baseline used only HR history.

\textbf{LSTM:}
The base model was a two-layer stacked LSTM with hidden size 128 for the 10-second horizon and 160 for the 30-, 60- and 90-second horizons. Input features were layer-normalized, and dropout of 0.20 was applied between recurrent layers and in the regression head. The final hidden state, mean-pooled hidden states, and most recent input feature vector were concatenated and passed through a fully connected regression head with rectified linear unit (ReLU) activation and dropout to generate the $H$-step HR prediction.

\textbf{Attention-LSTM:}
The Attention-LSTM used the same two-layer recurrent backbone, with hidden size 128 for 10 seconds and 160 for 30 and 60 seconds, and dropout of 0.25. A two-layer multilayer perceptron computed temporal attention scores over the hidden states, followed by softmax normalization. Attention was restricted to the most recent 40 time steps to emphasize recent physiological and workload dynamics. The attention-derived context vector was concatenated with the final hidden state and most recent input feature vector, then passed through a fully connected regression head to predict the future HR sequence.

\textbf{CNN-LSTM:}
The CNN-LSTM used a temporal convolutional feature extractor composed of three residual one-dimensional convolutional blocks, each with 64 channels, kernel size 5, batch normalization, ReLU activation, dropout, and dilation factors of 1, 2, and 4. The extracted features were passed to a two-layer LSTM with hidden size 128 for 10 seconds and 160 for 30 and 60 seconds, using dropout of 0.20. The LSTM output was followed by layer normalization and temporal attention. The final prediction was produced from the fused final hidden state, attention context vector, and most recent input feature vector.

\textbf{Baselines:}
We also evaluated an autoregressive (AR) neural baseline and a persistence baseline.
The autoregressive baseline used the previous 120 seconds of HR values only,
mapping the HR history directly to the prediction horizon $H$ through a linear
layer. Predictions were transformed back to the original HR scale using the
target mean and scale estimated from the training data. The persistence
baseline was non-trainable and predicted all future HR values by repeating the
most recent observed HR value. These HR-history-only baselines are intended to quantify how much
forecasting performance can be explained by short-term HR persistence alone.
They therefore serve a different purpose from the feature-ablation analysis,
which evaluates the incremental contribution of workload-related inputs within
the recurrent models.

\subsection{Training Procedure}
Trainable models were optimized using Huber loss, which is robust to occasional large HR prediction errors while remaining sensitive to smaller deviations. Optimization used AdamW with weight decay regularization. Across trainable models, we used a batch size of 64, up to 60 epochs, weight decay of $1\times10^{-4}$, and shuffled mini-batches. Validation loss was monitored after each epoch, and the checkpoint with the lowest validation loss was retained for testing. Early stopping was applied to reduce overfitting, and a ReduceLROnPlateau scheduler reduced the learning rate when validation loss plateaued. Learning rates were selected based on validation performance. The LSTM, Attention-LSTM, and CNN-LSTM used a learning rate of $7\times10^{-4}$, while the autoregressive neural baseline used $1\times10^{-3}$. Early stopping patience was 10 epochs for LSTM-based sequence models and 5 epochs for the autoregressive baseline. The persistence baseline was non-trainable and excluded from optimization, scheduling, and early stopping. Primary experiments used a random seed of 42 and were run on a single NVIDIA RTX A6000 GPU. To assess sensitivity to randomness and participant-level validation selection, the strict subject-independent 60-second LSTM experiments were also repeated using seeds 52 and 62, which also altered the validation-medic split.

\subsection{Experimental Design}

We evaluated three data-allocation regimes: (i) in-domain ruck-march
training, (ii) zero-shot transfer from physical exercise to ruck march, and
(iii) source pretraining followed by ruck-march fine-tuning. For all
ruck-march evaluations, data were split at the medic level before window
generation, and normalization parameters were estimated only from the
corresponding training partition and applied unchanged to validation and test
data. Because seven of the eight target medics also contributed
source-domain data, transfer was evaluated both across conditions and under
a strict subject-independent setting in which the test medic was also unseen
during source-domain pretraining as shown in Fig.~\ref{fig:protocol}.

\subsubsection{In-Domain Setting}

In the in-domain setting, models were trained and evaluated exclusively on the ruck march dataset, which served as the target domain. We used a leave-one-medic-out (LOMO) protocol. For each fold, one medic was held out for testing, and the remaining ruck march medics were split at the medic level into training and validation sets. A target-domain validation fraction of 20\% was used among the non-test medics, with at least one validation medic per fold. The scaler was fit only on the target-domain training windows and then applied to the validation and held-out test windows. This setting provides the baseline estimate of model performance when target-domain ruck march data are available for training.

\subsubsection{Zero-Shot Transfer}

In the zero-shot transfer setting, the model was pretrained on the source-domain physical training dataset and then evaluated directly on the target-domain ruck march dataset without any target-domain adaptation. Source-domain pretraining used a medic-wise training/validation split with a validation fraction of 20\%. The feature scaler was fit only on the source-domain training windows and saved with the pretrained checkpoint. During zero-shot evaluation, each ruck march medic was evaluated separately as a held-out target-domain test medic. The pretrained model and source-domain scaler were applied directly to the ruck march test windows, with no ruck march data used for training, validation, normalization fitting, model selection, or parameter updating. This setting evaluates whether physiological relationships learned from structured physical training data can generalize directly to field ruck march conditions.

\subsubsection{Transfer with Fine-Tuning}

In the fine-tuned transfer setting, the model was first pretrained on the source-domain physical training dataset and then adapted using target-domain ruck march data. For each LOMO fold, one ruck march medic was held out for testing, and the remaining ruck march medics were split at the medic level into fine-tuning training and validation sets using the same 20\% validation fraction as the in-domain setting. Supervised windows were generated after this split, ensuring that no windows from the held-out test medic were used during fine-tuning, validation, normalization fitting, checkpoint selection, or early stopping.

The pretrained weights were used to initialize the model before fine-tuning. During fine-tuning, all model layers remained trainable, allowing both the recurrent representation layers and the regression head to adapt to ruck march-specific dynamics. Fine-tuning used a reduced learning rate of $1\times10^{-4}$, a maximum of 40 epochs, and an early-stopping patience of 8 epochs. The best fine-tuned checkpoint was selected using validation loss and then evaluated only on the held-out ruck march medic. Comparing this regime against zero-shot transfer isolates the value of limited target-domain adaptation.

\subsubsection{Strict Subject-Independent Transfer}
\begin{figure*}[!t]
\centering
\resizebox{0.85\textwidth}{!}{%
\begin{tikzpicture}[
    font=\footnotesize,
    >=Latex,
    block/.style={
        draw,
        rounded corners=2pt,
        align=center,
        text width=2.8cm,
        minimum height=1.15cm,
        inner sep=4pt,
        line width=0.7pt
    },
    sourcebox/.style={
        block,
        draw=ZSblue,
        fill=ZSblue!12
    },
    targetbox/.style={
        block,
        draw=FTorange!85!black,
        fill=FTorange!12
    },
    testbox/.style={
        block,
        draw=black!65,
        fill=black!5,
        text width=2.9cm,
        minimum height=1.55cm
    },
    sourcearrow/.style={
        ->, semithick, draw=ZSblue
    },
    targetarrow/.style={
        ->, semithick, draw=FTorange!85!black
    }
]

\node[sourcebox] (source) at (0,0)
    {Physical-exercise data\\Exclude medic $i$};

\node[sourcebox] (pretrain) at (3.65,0)
    {Source pretraining\\Train / validation};

\node[sourcebox] (zs) at (7.3,0)
    {\textbf{Zero-shot model}\\
    Source weights and scaler};

\node[targetbox] (target) at (0,-2.05)
    {Ruck-march data\\Exclude medic $i$};

\node[targetbox] (adapt) at (3.65,-2.05)
    {Target fine-tuning\\Other medics only};

\node[targetbox] (ft) at (7.3,-2.05)
    {\textbf{Fine-tuned model}\\
    Validation-selected weights};

\node[testbox] (test) at (11.35,-1.025)
    {\textbf{Held-out medic $i$}\\
    Ruck-march test sessions\\
    Common evaluation};

\node[
    anchor=south west,
    font=\bfseries\footnotesize,
    text=ZSblue
] at (source.north west) {Source domain};

\node[
    anchor=south west,
    font=\bfseries\footnotesize,
    text=FTorange!85!black
] at (target.north west) {Target domain};

\draw[sourcearrow] (source) -- (pretrain);
\draw[sourcearrow] (pretrain) -- (zs);

\draw[targetarrow] (target) -- (adapt);
\draw[targetarrow] (adapt) -- (ft);

\draw[->,semithick,dashed,draw=black!65]
    (pretrain.south) --
    node[right,font=\scriptsize]{Initialize weights}
    (adapt.north);

\draw[sourcearrow]
    (zs.east) -- ([yshift=3mm]test.west);

\draw[targetarrow]
    (ft.east) -- ([yshift=-3mm]test.west);

\end{tikzpicture}%
}
\caption{Strict subject-independent transfer. In each fold,
medic $i$ is excluded from source pretraining, target
fine-tuning, validation, and normalization fitting.
Zero-shot and fine-tuned models are evaluated on the same
held-out ruck-march sessions. The protocol is repeated
for all eight medics.}
\label{fig:protocol}
\end{figure*}
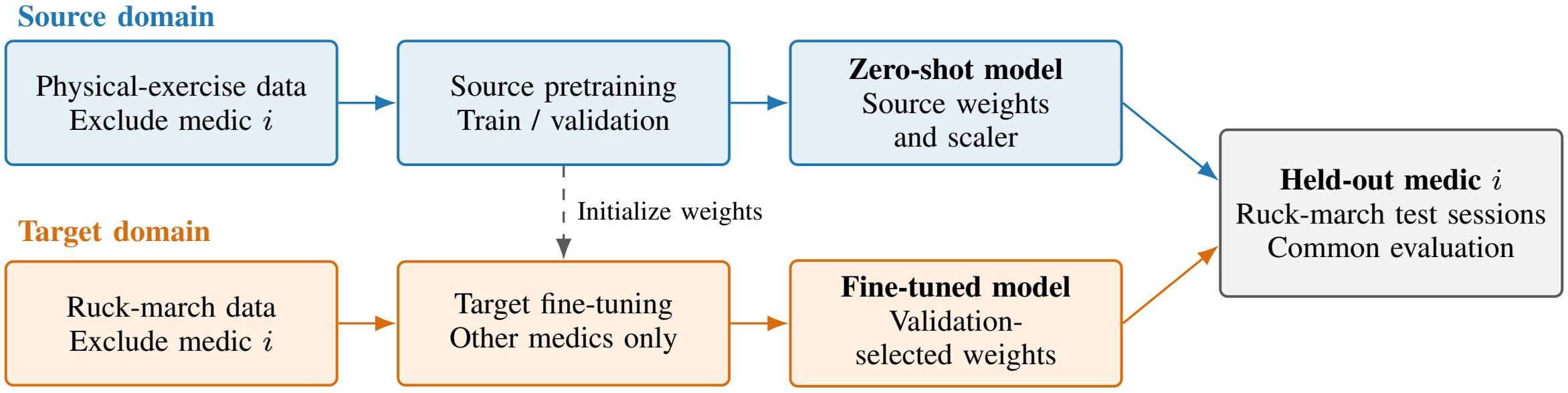

For each held-out target medic, all physical-exercise sessions from that
individual were removed before the source-domain training/validation split.
The resulting fold-specific source model and scaler were therefore trained
without data from the test medic, who was also excluded from target-domain
fine-tuning and validation, as shown in Fig.~\ref{fig:protocol}. Thus, the test medic contributed no data to
pretraining, adaptation, normalization fitting, model selection, or
validation. Strict subject-independent transfer was evaluated at 10-, 30-,
and 60-second horizons, with an additional 90-second LSTM analysis. At
60 seconds, the same protocol was used for feature robustness and target-data
efficiency analyses. Feature robustness compared HR only, HR with velocity
and acceleration, and the full feature set, while target-data efficiency
varied the number of complete target-training medics as
$k\in\{0,1,2,4,6\}$; $k=0$ denotes zero-shot transfer, while for
$k>0$ a separate target medic was retained for validation. For
$k\in\{1,2,4\}$, three deterministic target-medic subsets were evaluated,
and results were averaged within each held-out-medic analysis before
macro-averaging across test medics.

\subsection{Evaluation Metrics}

We evaluate predictive performance using mean absolute error (MAE), root mean
squared error (RMSE), and coefficient of determination ($R^2$). For a forecasting horizon of length $H$, the trajectory-level metrics are
computed across all predicted HR values from $t+1$ through $t+H$. Because this
trajectory average includes both shorter and longer lead times, we additionally
report exact endpoint MAE at $t+H$, denoted $\mathrm{MAE}_{t+H}$, and examine
MAE as a function of prediction lead time. For the strict subject-independent analyses, performance is first computed
separately for each held-out medic and then macro-averaged across the eight
medics, ensuring that participants with longer recordings do not receive
greater weight in the summary metrics. For paired comparisons between fine-tuned and zero-shot transfer, we define

\begin{equation}
\Delta \mathrm{MAE}
=
\mathrm{MAE}_{FT}
-
\mathrm{MAE}_{ZS}
\end{equation}

where negative values indicate lower error after fine-tuning.
Participant-level 95\% confidence intervals (CIs) were estimated using 10,000 bootstrap resamples of the eight held-out medics. Given the strong temporal persistence of HR at short lead times, hypothesis testing focused on the 30-, 60-, and 90-second horizons to assess the benefits of target-domain adaptation. Exact paired sign-flip tests were used to assess within-medic differences, with Holm correction applied separately to trajectory, endpoint, and AR baseline comparisons. Bootstrap CIs were unadjusted.

\section{Results and Discussion}

\subsection{In-Domain Forecasting Performance and Model Selection}

Before transfer analysis, candidate models were evaluated under in-domain
ruck-march forecasting to establish baseline performance and select the
backbone architectures. Table~\ref{tab:indomain_comparison} compares
persistence, autoregressive regression, LSTM, CNN-LSTM, and Attention-LSTM
across the 10-, 30-, and 60-second horizons. At 10 seconds, the AR baseline achieved the lowest MAE and RMSE
(1.224 and 1.972 bpm), confirming that immediate HR prediction is strongly
driven by recent HR persistence. At 30 seconds, the LSTM achieved the best
overall performance, with an MAE of 2.963 bpm, RMSE of 4.227 bpm, and
$R^2$ of 0.9415. At 60 seconds, the Attention-LSTM achieved the lowest
MAE of 5.039 bpm, while the LSTM remained highly competitive at 5.130 bpm. These results indicate that simple HR-history models are strong at short
lead times, whereas recurrent multivariate models become more competitive as
the forecast horizon increases. Based on this comparison, LSTM and
Attention-LSTM were selected for transfer analysis, with LSTM used for the
strict subject-independent robustness experiments.

\begin{table*}[!htbp]
\centering
\caption{In-domain ruck march forecasting performance across candidate
models and baselines. MAE and RMSE are reported in bpm; lower values indicate
better performance, whereas higher $R^2$ is preferred. The best result in each
horizon-metric pair is shown in bold.}
\label{tab:indomain_comparison}

\begin{tabular}{lccccccccc}
\hline
\multirow{2}{*}{\textbf{Model}}
& \multicolumn{3}{c}{\textbf{10-second horizon}}
& \multicolumn{3}{c}{\textbf{30-second horizon}}
& \multicolumn{3}{c}{\textbf{60-second horizon}} \\
\cline{2-4} \cline{5-7} \cline{8-10}
& \textbf{MAE} & \textbf{RMSE} & $\mathbf{R^2}$
& \textbf{MAE} & \textbf{RMSE} & $\mathbf{R^2}$
& \textbf{MAE} & \textbf{RMSE} & $\mathbf{R^2}$ \\
\hline

Persistence
& 1.437 & 2.240 & 0.9834
& 3.399 & 5.143 & 0.9161
& 5.689 & 8.320 & 0.7836 \\

AR baseline
& \textbf{1.224} & \textbf{1.972} & 0.9858
& 2.975 & 4.691 & 0.9264
& 5.171 & 7.718 & 0.8104 \\

LSTM
& 1.418 & 2.006 & \textbf{0.9861}
& \textbf{2.963} & \textbf{4.227} & \textbf{0.9415}
& 5.130 & 7.263 & 0.8335 \\

CNN-LSTM
& 1.463 & 2.055 & 0.9857
& 3.126 & 4.395 & 0.9373
& 5.539 & 7.572 & 0.8206 \\

Attention-LSTM
& 1.456 & 2.060 & 0.9853
& 3.142 & 4.448 & 0.9364
& \textbf{5.039} & \textbf{7.174} & \textbf{0.8389} \\

\hline
\end{tabular}
\end{table*}

\subsection{Feature Ablation Analysis}

To assess the contribution of HR history and workload-related signals, we performed feature ablation using the two strongest recurrent architectures from the in-domain comparison: LSTM and Attention-LSTM. Three input configurations were evaluated: (i) HR only, using historical HR; (ii) workload only, using velocity, acceleration, and player load; and (iii) all features, combining HR with workload signals. Table~\ref{tab:feature_ablation} summarizes results across the 10-, 30-, and 60-second horizons.

\begin{table*}[!htbp]
\centering
\caption{Feature ablation results for LSTM and Attention-LSTM models under in-domain ruck march forecasting. Lower MAE and RMSE indicate better performance, whereas higher $R^2$ is preferred. The best result in each horizon-metric pair is shown in bold.}
\label{tab:feature_ablation}
\setlength{\tabcolsep}{11pt}
\renewcommand{\arraystretch}{}
\resizebox{\textwidth}{!}{%
\begin{tabular}{llccc|ccc|ccc}
\hline
\multirow{2}{*}{\textbf{Model}} 
& \multirow{2}{*}{\textbf{Features}} 
& \multicolumn{3}{c|}{\textbf{10-second horizon}} 
& \multicolumn{3}{c|}{\textbf{30-second horizon}} 
& \multicolumn{3}{c}{\textbf{60-second horizon}} \\
\cline{3-11}
& & \textbf{MAE} & \textbf{RMSE} & $\mathbf{R^2}$ 
& \textbf{MAE} & \textbf{RMSE} & $\mathbf{R^2}$ 
& \textbf{MAE} & \textbf{RMSE} & $\mathbf{R^2}$ \\
\hline
LSTM 
& HR only 
& 1.541 & 2.300 & 0.9828 
& 3.490 & 5.212 & 0.9147 
& 5.848 & 8.433 & 0.7800 \\

LSTM 
& All features 
& \textbf{1.418} & \textbf{2.006} & \textbf{0.9861} 
& \textbf{2.963} & \textbf{4.227} & \textbf{0.9415} 
& \textbf{5.130} & \textbf{7.263} & \textbf{0.8335} \\

LSTM 
& Workload only 
& 15.374 & 18.281 & -0.1030 
& 15.209 & 18.108 & -0.1109 
& 14.998 & 17.838 & -0.0552 \\
\hline
Attention-LSTM 
& HR only 
& 1.539 & 2.293 & 0.9828 
& 3.463 & 5.223 & 0.9142 
& 5.808 & 8.402 & 0.7819 \\

Attention-LSTM 
& All features 
& \textbf{1.456} & \textbf{2.060} & \textbf{0.9853} 
& \textbf{3.142} & \textbf{4.448} & \textbf{0.9364} 
& \textbf{5.039} & \textbf{7.174} & \textbf{0.8389} \\

Attention-LSTM 
& Workload only 
& 14.708 & 17.662 & -0.0274 
& 15.770 & 18.733 & -0.1651 
& 17.063 & 20.232 & -0.4315 \\
\hline
\end{tabular}}%
\end{table*}

The results show that historical HR is the dominant predictor of future HR across all horizons. Both LSTM and Attention-LSTM performed strongly with HR-only input, confirming the importance of temporal persistence and recent physiological state. However, adding workload-related signals consistently improved performance. Compared with HR-only input, the all-feature LSTM reduced MAE by approximately 8.0\%, 15.1\%, and 12.3\% at the 10-, 30-, and 60-second horizons, respectively. For Attention-LSTM, the corresponding reductions were approximately 5.4\%, 9.3\%, and 13.2\%.

By contrast, workload-only models performed poorly for both architectures, with substantially higher errors and negative $R^2$ values across all horizons. This indicates that velocity, acceleration, and player load alone are insufficient for accurate HR forecasting because they do not encode baseline HR, individual cardiovascular response, accumulated strain, or recovery dynamics. Overall, workload signals provide complementary value, but accurate forecasting requires recent HR history. The contribution of these signals to cross-condition transfer is further examined under the strict subject-independent setting at the 60-second
horizon.

\begin{table*}[!htbp]
\centering
\caption{Cross-condition transfer performance for LSTM and
Attention-LSTM across in-domain, zero-shot, and fine-tuned settings.
MAE and RMSE are reported in bpm; lower values indicate better performance,
whereas higher $R^2$ is preferred. Bold values indicate the best result
within each architecture and horizon.}
\label{tab:transfer_results}

\begin{tabular}{llccccccccc}
\hline
\multirow{2}{*}{\textbf{Model}}
& \multirow{2}{*}{\textbf{Training Regime}}
& \multicolumn{3}{c}{\textbf{10-second horizon}}
& \multicolumn{3}{c}{\textbf{30-second horizon}}
& \multicolumn{3}{c}{\textbf{60-second horizon}} \\
\cline{3-5} \cline{6-8} \cline{9-11}
& & \textbf{MAE} & \textbf{RMSE} & $\mathbf{R^2}$
& \textbf{MAE} & \textbf{RMSE} & $\mathbf{R^2}$
& \textbf{MAE} & \textbf{RMSE} & $\mathbf{R^2}$ \\
\hline

LSTM
& In-domain
& 1.418 & \textbf{2.006} & \textbf{0.9861}
& \textbf{2.963} & \textbf{4.227} & \textbf{0.9415}
& 5.130 & 7.263 & 0.8335 \\

LSTM
& Zero-shot
& \textbf{1.398} & 2.098 & 0.9853
& 3.255 & 4.779 & 0.9275
& 5.465 & 7.686 & 0.8172 \\

LSTM
& Fine-tuned
& 1.490 & 2.131 & 0.9847
& 3.005 & 4.330 & 0.9383
& \textbf{4.894} & \textbf{6.983} & \textbf{0.8453} \\
\hline

Attention-LSTM
& In-domain
& 1.456 & \textbf{2.060} & \textbf{0.9853}
& \textbf{3.142} & \textbf{4.448} & \textbf{0.9364}
& \textbf{5.039} & \textbf{7.174} & \textbf{0.8389} \\

Attention-LSTM
& Zero-shot
& \textbf{1.410} & 2.094 & 0.9852
& 3.586 & 4.842 & 0.9240
& 5.481 & 7.786 & 0.8122 \\

Attention-LSTM
& Fine-tuned
& 1.543 & 2.193 & 0.9839
& 3.275 & 4.628 & 0.9311
& 5.209 & 7.349 & 0.8305 \\
\hline
\end{tabular}
\end{table*}

\subsection{Cross-Condition and Subject-Independent Transfer}

After identifying LSTM and Attention-LSTM as the strongest multivariate
sequence architectures, we evaluated whether models trained on physical
exercise data could generalize to ruck march HR forecasting.
Table~\ref{tab:transfer_results} compares in-domain training, zero-shot
transfer, and transfer with ruck march fine-tuning across the 10-, 30-, and
60-second horizons.

At the 10-second horizon, all three training regimes achieved similar
performance for both architectures. This result should be interpreted in the
context of substantial short-term HR persistence, as also indicated by the
persistence and AR baselines. At 30 seconds, LSTM zero-shot transfer achieved
an MAE of 3.255 bpm compared with 2.963 bpm for in-domain training, while
fine-tuning reduced MAE to 3.005 bpm. Attention-LSTM showed a similar pattern,
with MAE decreasing from 3.586 bpm under zero-shot transfer to 3.275 bpm after
fine-tuning. At 60 seconds, fine-tuning reduced LSTM MAE from 5.465 to 4.894 bpm and
Attention-LSTM MAE from 5.481 to 5.209 bpm. These results indicate that
physical-exercise pretraining provides useful cross-condition transfer, while
target-domain adaptation becomes increasingly beneficial at longer horizons.

Because seven of the eight ruck-march medics also contributed
physical-exercise data, cross-condition transfer does not necessarily require
generalization to an unseen individual. We therefore also evaluated transfer
under a strict subject-independent protocol in which the held-out ruck-march
medic was excluded from source-domain pretraining for each fold.

Under strict subject independence, the longer-horizon transfer pattern
was preserved (Table~\ref{tab:si_transfer}). At 30 seconds, fine-tuning
reduced trajectory MAE from 3.234 to 2.970 bpm, corresponding to an 8.2\%
reduction. At 60 seconds, MAE decreased from 5.700 to 5.060 bpm, an 11.2\%
reduction. At 10 seconds, trajectory MAE was similar for zero-shot and
fine-tuned transfer (1.424 and 1.476 bpm, respectively), consistent with the
strong influence of immediate HR persistence. Extending the same evaluation
to 90 seconds reduced trajectory MAE from 7.736 to 6.522 bpm, corresponding
to a 15.7\% reduction.

\begin{table*}[t]
\centering
\caption{Strict subject-independent LSTM transfer performance.
Trajectory MAE averages predictions from $t+1$ through $t+H$, whereas
endpoint MAE is computed only at $t+H$. Values are reported in bpm.
``Fine-tuning better'' indicates the number of held-out medics with lower endpoint
MAE after fine-tuning.}
\label{tab:si_transfer}

\begin{tabular}{cccccc}
\hline
\textbf{Horizon}
& \textbf{Zero-shot trajectory}
& \textbf{Fine-tuned trajectory}
& \textbf{Zero-shot endpoint}
& \textbf{Fine-tuned endpoint}
& \textbf{Fine-tuning better} \\
\hline
10 s & \textbf{1.424} & 1.476 & 2.301 & \textbf{2.159} & 7/8 \\
30 s & 3.234 & \textbf{2.970} & 5.327 & \textbf{4.782} & 7/8 \\
60 s & 5.700 & \textbf{5.060} & 8.746 & \textbf{8.157} & 7/8 \\
90 s & 7.736 & \textbf{6.522} & 11.159 & \textbf{10.414} & 7/8 \\
\hline
\end{tabular}
\end{table*}

Because trajectory-level metrics average predictions over the complete
forecast sequence, exact endpoint performance was also examined separately.
Fine-tuning reduced endpoint MAE from 2.301 to 2.159 bpm at $t+10$, from
5.327 to 4.782 bpm at $t+30$, from 8.746 to 8.157 bpm at $t+60$, and from
11.159 to 10.414 bpm at $t+90$. Endpoint MAE improved for seven of eight
held-out medics at each horizon.

\begin{figure*}[!htbp]
\centering
\includegraphics[width=0.95\textwidth]{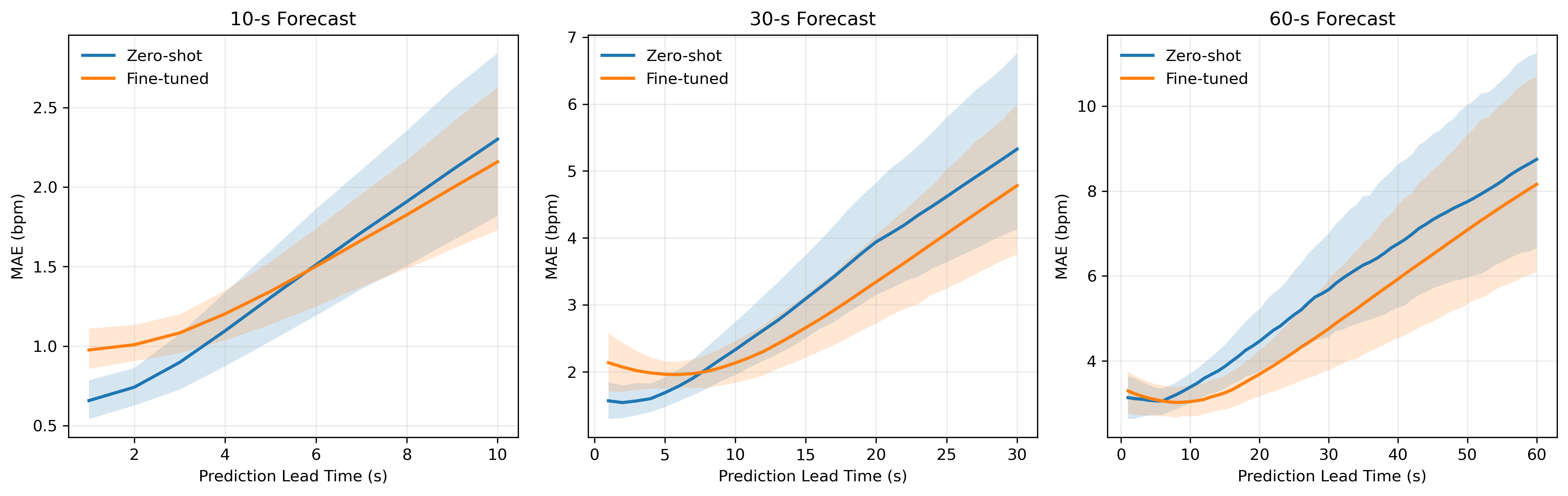}
\caption{Strict subject-independent LSTM MAE as a function of prediction
lead time for zero-shot and fine-tuned transfer at 10-, 30-, and 60-second
forecasting horizons. Solid lines show the macro-average MAE across the eight
held-out medics at each forecast step, and shaded regions denote 95\%
participant-level bootstrap confidence intervals based on 10,000 resamples.}
\label{fig:si_leadtime}
\end{figure*}

The lead-time analysis in Fig.~\ref{fig:si_leadtime} further clarifies
the horizon-dependent effect of adaptation. At the 10-second horizon,
zero-shot transfer performs better at the earliest lead times, and the two
curves converge toward the end of the forecast. At 30 and 60 seconds,
zero-shot and fine-tuned errors are similar initially but progressively
separate as lead time increases, with fine-tuning producing lower error toward
the most distant forecast steps. This pattern is consistent with the endpoint
results and indicates that target-domain adaptation becomes more beneficial as
prediction extends farther from the observed HR history.

Participant-level analysis showed the same longer-horizon
pattern. Using
$\Delta\mathrm{MAE}=\mathrm{MAE}_{FT}-\mathrm{MAE}_{ZS}$,
the paired trajectory-MAE differences were $-0.264$ bpm at
30 seconds (95\% CI $[-0.507,-0.075]$), $-0.640$ bpm at
60 seconds (95\% CI $[-1.065,-0.187]$), and $-1.214$ bpm
at 90 seconds (95\% CI $[-1.893,-0.618]$). In contrast,
the 10-second trajectory difference was small
($+0.052$ bpm, 95\% CI $[-0.072,0.167]$).
Exact paired sign-flip tests yielded Holm-adjusted
$p$-values of $0.0469$, $0.0469$, and $0.0234$ across
the three longer-horizon trajectory comparisons,
respectively.

For exact endpoint MAE, the paired differences were
$-0.545$ bpm at 30 seconds (95\% CI $[-0.924,-0.221]$),
$-0.589$ bpm at 60 seconds (95\% CI $[-0.907,-0.305]$),
and $-0.745$ bpm at 90 seconds
(95\% CI $[-1.161,-0.351]$).
All three endpoint comparisons remained statistically
significant after Holm correction
($p_{\mathrm{adj}}=0.0469$).

In the cross-condition setting, the AR baseline remained
a strong comparator at 60 seconds. The fine-tuned LSTM
reduced trajectory MAE by 0.277 bpm relative to AR
(95\% CI $[-0.539,-0.033]$), although the paired sign-flip
test was not significant ($p_{\mathrm{adj}}=0.0859$).
At the exact $t+60$ endpoint, MAE decreased from
8.836 bpm for AR to 7.964 bpm for the fine-tuned LSTM,
with lower error for all eight medics
(95\% CI $[-1.219,-0.501]$,
$p_{\mathrm{adj}}=0.0156$).
Together, these results suggest that recent HR history
strongly influences short-lead forecasting performance,
whereas target-domain adaptation provides greater
benefits at longer lead times.

\subsection{Feature Robustness and Target-Data Efficiency}

To examine whether subject-independent transfer was driven primarily by
HR persistence or by the cumulative Player Load representation, the
60-second LSTM analysis was repeated with three input configurations:
HR only, HR with velocity (V) and acceleration (A), and the full feature set including Player Load (PL).
Table~\ref{tab:si_feature_robustness} summarizes the results.

\begin{table}[!htbp]
\centering
\caption{Feature robustness for strict subject-independent
60-second LSTM transfer. MAE values are reported in bpm. ZS and FT denote
zero-shot and fine-tuned transfer, respectively.}
\label{tab:si_feature_robustness}

\resizebox{\columnwidth}{!}{%
\begin{tabular}{lcccc}
\hline
\textbf{Features}
& \textbf{ZS MAE}
& \textbf{FT MAE}
& \textbf{ZS $t+60$}
& \textbf{FT $t+60$} \\
\hline

HR only
& 6.593
& 5.806
& 9.823
& 9.338 \\

HR + V + A
& \textbf{5.514}
& \textbf{4.836}
& \textbf{8.633}
& \textbf{7.915} \\

HR + V + A + PL
& 5.700
& 5.060
& 8.746
& 8.157 \\

\hline
\end{tabular}
}
\end{table}

HR-only transfer remained reasonably accurate, confirming the importance
of recent HR persistence. However, adding velocity and acceleration reduced
zero-shot MAE from 6.593 to 5.514 bpm and fine-tuned MAE from 5.806 to
4.836 bpm, indicating that movement-related signals provide complementary
information beyond HR history. Removing Player Load did not degrade
performance, showing that the longer-horizon transfer benefit does not depend
on the cumulative Player Load representation.

We next evaluated how much target-domain data were required for
fine-tuning by varying the number of complete target-training medics while
retaining a separate target medic for validation when $k>0$. Table~\ref{tab:data_efficiency}
summarizes the 60-second results. Fine-tuning with one target-training medic
was variable and did not improve the macro-average over zero-shot transfer.
With two medics, MAE decreased from 5.700 to 5.311 bpm, and with four medics
to 5.127 bpm. Using all six available target-training medics yielded an MAE
of 5.060 bpm. Four medics therefore recovered approximately 89.5\% of the
trajectory-MAE improvement and 86.2\% of the endpoint improvement achieved
with all six medics, indicating diminishing returns as additional target-domain
data were introduced.

\begin{table}[!htbp]
\centering
\caption{Target-data efficiency for strict subject-independent 60-second LSTM fine-tuning. Training duration and complete-session counts are averaged across evaluation folds and participant subsets; MAE values are reported in bpm.}
\label{tab:data_efficiency}
\resizebox{\columnwidth}{!}{%
\begin{tabular}{ccccc}
\hline
\textbf{Training Medics}
& \textbf{Mean min}
& \textbf{Mean sessions}
& \textbf{MAE}
& \textbf{$t+60$ MAE} \\
\hline
0 & 0.0   & 0.00 & 5.700 & 8.746 \\
1 & 102.4 & 1.71 & 5.874 & 8.861 \\
2 & 196.1 & 3.38 & 5.311 & 8.437 \\
4 & 389.6 & 6.71 & 5.127 & 8.238 \\
6 & 564.8 & 9.63 & 5.060 &
8.157 \\
\hline
\end{tabular}
}
\end{table}

The subject-independent 60-second results were also consistent across
the three random-seed/validation-split configurations. For seeds 42, 52, and
62, zero-shot MAEs were 5.700, 5.899, and 5.480 bpm, respectively
(mean $\pm$ SD: $5.693 \pm 0.210$ bpm), whereas fine-tuned MAEs were
5.060, 5.039, and 5.069 bpm
($5.056 \pm 0.015$ bpm). Fine-tuned endpoint MAE was similarly stable
($8.153 \pm 0.004$ bpm). Because the random seed also determines the
validation-medic split, these results reflect joint random-seed and
validation-split sensitivity.

Finally, performance was examined during more rapid HR changes,
characterized by the absolute observed 60-second HR change,
$|\Delta \mathrm{HR}_{60}|=|\mathrm{HR}_{t+60}-\mathrm{HR}_{t}|$. In the
upper quartile of $|\Delta \mathrm{HR}_{60}|$, zero-shot endpoint MAE was 17.322 bpm
and fine-tuned endpoint MAE was 16.218 bpm, corresponding to a paired reduction of
1.105 bpm (95\% CI $[-1.924,-0.312]$). In the remaining 75\% of windows,
endpoint MAE decreased from 5.728 to 5.318 bpm. Rapid transitions were therefore
substantially more difficult to forecast, but showed a larger absolute benefit
from target-domain adaptation.

While the results demonstrate the potential of cross-activity transfer, several limitations remain. The results should be interpreted within the scope of the present cohort and forecasting task. The ruck-march domain included eight medics and 13 sessions, and environmental variables such as temperature, humidity, and terrain were unavailable. Moreover, forecasting error does not correspond to a universal operational threshold, since acceptable error depends on the downstream monitoring objective and decision costs. Future work should therefore validate the approach in larger and more diverse cohorts and examine contextual, personalized, and uncertainty-aware forecasting.

\section{Conclusion}

This study examined wearable-based heart rate (HR) forecasting during field ruck march
activities using in-domain training, zero-shot transfer, and fine-tuned
transfer. The findings show that transfer performance is strongly
horizon-dependent. Under strict subject-independent evaluation,
zero-shot transfer remained effective, while limited ruck-march fine-tuning
provided increasingly greater benefit at longer horizons, including at
90 seconds. Lead-time and endpoint analyses further showed that adaptation
primarily limits error growth farther into the forecast. Feature-robustness
results demonstrated that this benefit extends beyond HR persistence and does
not depend on cumulative Player Load. These findings support a practical
strategy in which models are pretrained on more accessible physical-exercise
data and selectively adapted with ruck-march data. Future work should
validate this approach in larger and more diverse cohorts and investigate
personalized and uncertainty-aware forecasting.

\section*{Acknowledgment}
This study was funded by the Department of Defense via the Harnessing Emerging Research Opportunities to Empower Soldiers (HEROES) program. OPSEC PR2026-3693

\bibliographystyle{IEEEtran}
\bibliography{references}

@article{yaldiz2023early,
  title={Early prediction of impending Exertional heat stroke with Wearable Multimodal sensing and anomaly detection},
  author={Yaldiz, Cem O and Buller, Mark J and Richardson, Kristine L and An, Sungtae and Lin, David J and Satish, Aprameya and Driver, Kyla and Atkinson, Emma and Mesite, Timothy and King, Christopher and others},
  journal={IEEE Journal of Biomedical and Health Informatics},
  volume={27},
  number={12},
  pages={5803--5814},
  year={2023},
  publisher={IEEE}
}

@article{lin2023predicting,
  title={Predicting soldier performance on structured military training marches with wearable accelerometer and physiological data},
  author={Lin, David J and Satish, Aprameya and Richardson, Kristine LS and An, Sungtae and Yaldiz, Cem O and Buller, Mark and Driver, Kyla and Atkinson, Emma and Mesite, Timothy and King, Christopher and others},
  journal={IEEE Sensors Journal},
  volume={24},
  number={1},
  pages={403--413},
  year={2023},
  publisher={IEEE}
}

@inproceedings{looney2022predicting,
  title={Predicting Individualized Cardiovascular Responses To Loaded Military Exercise},
  author={Looney, David P and Holden, Lucas D and Lavoie, Elizabeth M and Vangala, Sai V and Santee, William R and Tharion, William J and Potter, Adam W},
  booktitle={Medicine \& Science in Sports \& Exercise},
  volume={54},
  pages={136--136},
  year={2022},
  organization={Lippincott Williams \& Wilkins}
}

@article{lokare2017activity,
  title={Activity-aware physiological response prediction using wearable sensors},
  author={Lokare, Namita and Zhong, Boxuan and Lobaton, Edgar},
  journal={Inventions},
  volume={2},
  number={4},
  pages={32},
  year={2017},
  publisher={MDPI}
}

@article{stephenson2021applying,
  title={Applying heart rate variability to monitor health and performance in tactical personnel: A narrative review},
  author={Stephenson, Mark D and Thompson, Andrew G and Merrigan, Justin J and Stone, Jason D and Hagen, Joshua A},
  journal={International Journal of Environmental Research and Public Health},
  volume={18},
  number={15},
  pages={8143},
  year={2021},
  publisher={MDPI}
}

@article{zaluska2026wearable,
  title={Wearable Technologies in Team Sports: A Systematic Review of Their Role in Training Load Management and Injury Prevention},
  author={Zaluska, Urszula and Szymczyk, Simone and Barczuk, Patryk and Pluta, Natalia and Stobi{\'n}ski, Karol and Marcinkowska, Anna and Lech, Jakub and P{\l}usa, Aleksandra and Kopyt, Weronika and J{\'o}{\'z}wiak, Sabina},
  journal={Quality in Sport},
  volume={53},
  pages={70197--70197},
  year={2026}
}

@article{vanbibber2026optimizing,
  title={Optimizing Athletic Performance and Safety With Wearable Technology},
  author={VanBibber, Helina D and Moyal, Andrew and Smith, Kira and Geletka, Benjamin and Pekarski, Brent and Harlow, Ethan and Seshadri, Dhruv and Calcei, Jacob G and Voos, James E},
  journal={Video Journal of Sports Medicine},
  volume={6},
  number={2},
  pages={26350254251406285},
  year={2026},
  publisher={SAGE Publications Sage CA: Los Angeles, CA}
}

@article{kutilek2017wearable,
  title={Wearable systems and methods for monitoring psychological and physical condition of soldiers},
  author={Kut{\'\i}lek, Patrik and Volf, Petr and V{\'\i}te{\v{c}}kov{\'a}, Sl{\'a}vka and Smr{\v{c}}ka, Pavel and Lhotsk{\'a}, Lenka and H{\'a}na, Karel and K{\v{r}}iv{\'a}nek, V{\'a}clav and Dosko{\v{c}}il, Radek and Navr{\'a}til, Leo{\v{s}} and Hon, Zden{\v{e}}k and others},
  journal={Advances in Military Technology},
  volume={12},
  number={2},
  pages={259--280},
  year={2017}
}

@article{arcidiacono2023peak,
  title={Peak performance and cardiometabolic responses of modern US army soldiers during heavy, fatiguing vest-borne load carriage},
  author={Arcidiacono, Danielle M and Lavoie, Elizabeth M and Potter, Adam W and Vangala, Sai V and Holden, Lucas D and Soucy, Hope Y and Karis, Anthony J and Friedl, Karl E and Santee, William R and Looney, David P},
  journal={Applied Ergonomics},
  volume={109},
  pages={103985},
  year={2023},
  publisher={Elsevier}
}

@article{looney2020cardiovascular,
  title={Cardiovascular And Metabolic Responses Of US Army Soldiers During Heavy Military Rucksack Carriage},
  author={Looney, David P and Doughty, Elizabeth M and Marrero, Andrew S and Figueiredo, Peter S and Welles, Alexander P and Santee, William R and McClung, Holly L and Sanford, Diana P and Potter, Adam W},
  journal={Medicine \& Science in Sports \& Exercise},
  volume={52},
  number={7S},
  pages={1075--1075},
  year={2020}
}

@incollection{bustos2021fatigue,
  title={Fatigue assessment through physiological monitoring during march-run series: preliminary results},
  author={Bustos, D and Guedes, JC and Vaz, M{\'a}rio and Costa, J Torres and Fernandes, RJ and Santos Baptista, J},
  booktitle={Occupational and Environmental Safety and Health III},
  pages={307--319},
  year={2021},
  publisher={Springer}
}

@article{buller2013estimation,
  title={Estimation of human core temperature from sequential heart rate observations},
  author={Buller, Mark J and Tharion, William J and Cheuvront, Samuel N and Montain, Scott J and Kenefick, Robert W and Castellani, John and Latzka, William A and Roberts, Warren S and Richter, Mark and Jenkins, Odest Chadwicke and others},
  journal={Physiological measurement},
  volume={34},
  number={7},
  pages={781--798},
  year={2013},
  publisher={IOP Publishing}
}

@article{laxminarayan2014human,
  title={Human core temperature prediction for heat-injury prevention},
  author={Laxminarayan, Srinivas and Buller, Mark J and Tharion, William J and Reifman, Jaques},
  journal={IEEE journal of biomedical and health informatics},
  volume={19},
  number={3},
  pages={883--891},
  year={2014},
  publisher={IEEE}
}

@article{buller2015real,
  title={Real-time core body temperature estimation from heart rate for first responders wearing different levels of personal protective equipment},
  author={Buller, Mark J and Tharion, William J and Duhamel, Cynthia M and Yokota, Miyo},
  journal={Ergonomics},
  volume={58},
  number={11},
  pages={1830--1841},
  year={2015},
  publisher={Taylor \& Francis}
}

@article{schermann2018probability,
  title={Probability of heat intolerance: standardized interpretation of heat-tolerance testing results versus specialist judgment},
  author={Schermann, Haggai and Craig, Erin and Yanovich, Einat and Ketko, Itay and Kalmanovich, Gary and Yanovich, Ran},
  journal={Journal of athletic training},
  volume={53},
  number={4},
  pages={423--430},
  year={2018},
  publisher={National Athletic Trainers Association}
}

@article{buller2022gait,
  title={Gait instability and estimated core temperature predict exertional heat stroke},
  author={Buller, Mark and Fellin, Rebecca and Bursey, Max and Galer, Meghan and Atkinson, Emma and Beidleman, Beth A and Marcello, Michael J and Driver, Kyla and Mesite, Timothy and Seay, Joseph and others},
  journal={British journal of sports medicine},
  volume={56},
  number={8},
  pages={446--451},
  year={2022},
  publisher={BMJ Publishing Group Ltd and British Association of Sport and Exercise Medicine}
}

@article{merrigan2023validation,
  title={Validation of Garmin and Polar devices for continuous heart rate monitoring during common training movements in tactical populations},
  author={Merrigan, Justin J and Stovall, J Hannah and Stone, Jason D and Stephenson, Mark and Finomore, Victor S and Hagen, Joshua A},
  journal={Measurement in Physical Education and Exercise Science},
  volume={27},
  number={3},
  pages={234--247},
  year={2023},
  publisher={Taylor \& Francis}
}

@article{raju2026generalize,
  title={Generalize Then Personalize: Wearable-Based Heart Rate Forecasting Under Scarce Ruck-March Data},
  author={Raju, Muntaqim Ahmed and Ma, Ruizhe and Ramsay, John W and Cornell, David J},
  journal={arXiv preprint arXiv:2611.14849},
  year={2026}
}

\end{document}